\PassOptionsToPackage{table,dvipsnames}{xcolor}
\documentclass[11pt]{article}

\usepackage[final]{acl}
\usepackage{xcolor}
\usepackage[most]{tcolorbox}
\usepackage{xcolor}
\usepackage{xspace}
\usepackage{amssymb}
\usepackage{listings}
\usepackage{array}

\lstdefinestyle{memjson}{basicstyle=\ttfamily\scriptsize,columns=fullflexible,
  breaklines=true,breakatwhitespace=true,numbers=none,xleftmargin=6pt,
  showstringspaces=false,escapeinside={(*}{*)}}

\usepackage{times}
\usepackage{latexsym}

\usepackage[T1]{fontenc}
\usepackage[utf8]{inputenc}
\usepackage{microtype}
\usepackage{inconsolata}
\usepackage{graphicx}
\usepackage{booktabs}
\usepackage{multirow}
\usepackage{amsfonts}
\usepackage{amsmath}
\usepackage{nicefrac}
\usepackage{colortbl,caption}

\makeatletter
\newcommand\footnoteref[1]{\protected@xdef\@thefnmark{\ref{#1}}\@footnotemark}
\makeatother
\newcolumntype{P}[1]{>{\centering\arraybackslash}p{#1}}

\title{SARA: Stepwise Advisory Agent \\with Counterfactual Repair Augmentation}

\author{Sang-eun Han \\
  Seoul National University \\
  \texttt{gkstkddms00@snu.ac.kr} \\\And
  Dae Woong Jo\\
  KT \\
  \texttt{dw.jo@kt.com} \\ \And
  Seung-won Hwang \\
  Seoul National University \\
  \texttt{seungwonh@snu.ac.kr} \\
  }

\begin{document}
\maketitle

\begin{abstract}
 We introduce SARA (Stepwise Advisory Agent with Counterfactual Repair Augmentation), a dual-agent framework where an advisory agent repairs a failed trajectory from the base agent. Given a failed trajectory, unlike existing work identifying a failed action,
 SARA identifies a failed hypothesis and
 experiments with a repaired hypothesis.
 Experiment with a counterfactual rollout is successful if task succeeds, and successful experiments are stored into memory. 
 At inference time, an advisory agent retrieves these verified experiences and provides step-level verbal feedback, requiring neither model parameters nor additional rollouts during live execution.
This structure allows online learning, which is critical for training from accumulating real-world user requests.
 Experiments on agentic coding (AppWorld) show that SARA consistently improves task performance, while its hypothesis-based reasoning framework also transfers to spatial decision making (ALFWorld).
\end{abstract}

\section{Introduction}
\label{sec:intro}

Recent advances in Large Language Models (LLMs) have produced agents that
solve complex multi-step tasks, such as multi-turn code generation with
API calls~\cite{trivedi2024appworld} and spatial decision
making~\cite{shridhar2020alfworld}. %
To steer the behavior of such agents, verbal feedback, a supervision
signal expressed in natural language, has drawn growing
attention~\cite{shinn2023reflexion,zhao2024expel,zhang2025agentic}.
Verbal feedback qualitatively indicates what went wrong and how to
proceed, which a single scalar reward cannot capture.
This feedback can be inserted to the context of LLM-based agent and thus condition its subsequent trajectory.

Particularly, step-level verbal feedback provides the supervision at
individual reasoning steps,
playing a key role in long-horizon tasks where the early mistakes compound across steps~\cite{zhai2025empowering,wang2025steca}.
However, prior methods for step-level verbal feedback suffer from two critical weaknesses.

First, task outcome is attributed to causally irrelevant steps, a phenomenon we refer to as spurious credit assignment.
The vast majority of existing
techniques~\cite{shinn2023reflexion,zhao2024expel,zhang2025agentic,suzgun2025dynamic,liu2025contextual} draft verbal
feedback by LLM reflection over the trajectory and
its task outcome, yet none isolates the effect of the feedback by
comparing minimally different rollouts.
Our analysis reveals that the majority of verbal feedbacks drafted from reflection fail to reliably improve the task outcome, suggesting the prevalence of spurious credit assignment~(see Section~\ref{sec:pass_analysis}).

Second, existing methods do not allow online learning, which is critical for real-world deployment.
In deployment setting, new types of user requests emerge through time and a fixed train set fails to fully cover them.
Existing methods fail to benefit from these test-time user requests, as they require modifying model parameters or repeated rollouts during task execution.
Fine-tuning approaches such as Agent-R~\cite{yuan2025agent} equip the agent with step-level correction through parameter updates, which presumes fixed model throughout the test time.
SLSC-MCTS~\cite{zhai2025empowering} integrates verbal feedback into Monte Carlo Tree Search~(MCTS) at test time,
which requires restoring the environment to an earlier state for every branch explored.
Satisfying this requirement is infeasible in live execution, where the environment state cannot be restored once actions
such as purchasing a product are executed.

\begin{figure}[t]
    \centering
    \includegraphics[width=\columnwidth]{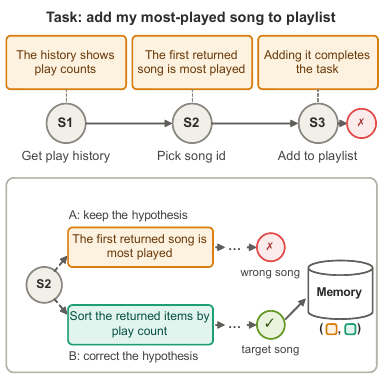}
    \caption{\textbf{SARA.} For a failed step (S2), SARA repairs the agent’s stated hypothesis and collects rollouts to compare the task outcomes. A repair that turns the failure into a success is stored in memory.  }
    \label{fig:intro}
\end{figure}

To address these gaps, we propose \textbf{SARA} (\textbf{S}tepwise
\textbf{A}dvisory Agent with counterfactual \textbf{R}epair
\textbf{A}ugmentation), a dual-agent framework in which a base agent
performs the task and an advisory agent interleaves step-level verbal
feedback.
Our distinction is two-fold.

First, SARA repairs hypothesis as unit, which is belief state behind each action.
By isolating the agent's belief state from its action, we allow SARA to verify each belief state in counterfactual scenarios~(Section~\ref{sec:count_rollout}).
Figure~\ref{fig:intro} shows for a failed step
$s_2$ SARA
drafts a candidate repair, into an alternative hypothesis, sorting by play count before returning the song.
Second, SARA requires neither parameter access nor additional rollouts in live execution.
As shown in Figure~\ref{fig:intro}, a repair is stored in the memory as text.
At test time, the advisory agent retrieves the top-$k$ memory items using the current step's hypothesis as the retrieval key, and inserts verbal feedback based on the retrieved repairs that were verified.

We evaluate SARA on AppWorld, a long-horizon benchmark of API-driven
tasks, and test its generalization on ALFWorld, a spatial decision-making benchmark.
On AppWorld, SARA shows consistent gains across three LLMs and both
test splits, improving task goal completion by up to $30.5$ points when the feedback is injected.
Notably, verbalizing the hypothesis alone improves over plain ReAct by up to $+11.9$ points.
On ALFWorld, the benefit of exposing the hypothesis transfers, increasing success rate up to $+6.7$ and shortening the trajectory length by roughly $30$\%.

\section{Related Work}

\paragraph{Verbal and Step-Level Feedback for LLM Agents}
Verbal feedback has emerged as an effective outcome reward, refining model outputs iteratively in Self-Refine~\cite{madaan2023self} and carrying reflective memories across trials in Reflexion~\cite{shinn2023reflexion}, while
AGILE~\cite{feng2024agile} draws the reward from humans at a
significant inference-time cost.
Step-level feedback is critical in long-horizon reasoning, where early
errors propagate~\cite{uesato2022solving,lightman2024let}, and existing methods obtain it either by fine-tuning on constructed training data, as in Agent-R~\cite{yuan2025agent}, or by search at inference time, as in SLSC-MCTS~\cite{zhai2025empowering}, which assume parameter access or rollouts during live execution.
In contrast, SARA derives step-level feedback from memory retrieval, and
therefore requires neither.

\paragraph{Self-Reflective Memory for LLM Agents}
Another line of work improves LLM agents by constructing persistent memories from self-reflection over past experiences~\cite{zhang2025survey}. Reflexion~\cite{shinn2023reflexion} stores trajectory-level reflections to guide future trials, while ExpeL~\cite{zhao2024expel}, AutoGuide~\cite{fu2024autoguide}, CER~\cite{liu2025contextual}, Dynamic CheatSheet~\cite{suzgun2025dynamic} and ACE~\cite{zhang2025agentic} distill successful and failed executions into reusable rules or context-aware guidelines.
These memories are generated by reflecting on what happened during execution, resulting in unverified rules that provide limited guidance for repairing a new failure.
In this work, we construct a minimally repaired counterfactual
trajectory that succeeds, rather than reflecting solely on the
observed one, and then reflect on \emph{why} the repair resolved the
failure and \emph{which hypothesis was responsible for the outcome}.
The resulting memory therefore captures 
 causally verified supervision for generating step-level guidance.
\section{Preliminaries}
\label{sec:prelim}

\subsection{Problem Definition}
We model the agent's task as an episodic, finite-horizon
partially observable Markov decision process (POMDP)
$\mathcal{M} = (\mathcal{S}, \mathcal{A}, \Omega, T, O, R)$,
where $\mathcal{S}$ is the set of environment states,
$\mathcal{A}$ the action space,
and $\Omega$ the observation space.
At step $t$, the agent in state $s_t \in \mathcal{S}$ takes an action
$a_t \in \mathcal{A}$, upon which the environment transitions to
$s_{t+1} \sim T(\cdot \mid s_t, a_t)$ and emits an observation
$o_t \sim O(\cdot \mid s_{t+1}, a_t)$.
Both actions and observations are text in our setting,
where an action is an executable command such as an API call, and an observation is the environment's response
such as an execution result.
The agent does not observe $s_t$ directly and must act on a
\emph{belief state}~(or `belief' in short), the posterior over unobserved states given the interaction history.
The environment returns a sparse, terminal reward
$R(\tau) \in [0,1]$ at the end of an episode,
indicating whether the trajectory
$\tau = (a_1, o_1, \ldots, a_T, o_T)$ satisfies the task goal.
This sparsity is the root of the credit assignment problem we target,
as $R(\tau)$ evaluates the trajectory as a whole and provides no signal
about which step caused a failure.

\subsection{ReAct Agents}
ReAct~\citep{yao2022react} is a base agent that inserts a \emph{thought}
$z_t$ at each step, which is a free-form reasoning string that the agent
generates before acting.
The thought does not affect the environment
state, but it is appended to the context and conditions
subsequent decisions.
The belief on which the agent acts remains implicit in this context, distributed across thoughts and observations.
Writing $c_t = (z_{<t}, a_{<t}, o_{<t})$ for the interaction context
at step $t$, the ReAct policy $\pi$ factorizes each step as
\begin{equation}
    z_t \sim \pi(\cdot \mid c_t),
    \qquad
    a_t \sim \pi(\cdot \mid c_t, z_t),
\label{eq:react}
\end{equation}
where $\pi$ is realized by a frozen LLM prompted with $c_t$.
We treat $\pi$ as a black box and assume sampling access only,
without access to parameters, gradients, or token-level likelihoods.
\section{Proposed Method}

\subsection{Hypothesis as the Unit of Intervention}

As illustrated in Section 1, unlike existing approaches intervening directly on actions, we view actions as consequences of the agent's underlying beliefs.
An action does not explicitly show the underlying belief, so revising a failed action leaves no claim that can be verified or transferred.

In contrast, we extract \emph{hypothesis} $h$ supporting each action,
by letting the agent to explicitly verbalize it before
generating each action:
\begin{equation}
h_t \sim \pi(\cdot \mid c_t),
\end{equation}
followed by reasoning and action generation below:
\begin{equation}
z_t \sim \pi(\cdot \mid c_t,h_t), \qquad
a_t \sim \pi(\cdot \mid c_t,h_t,z_t).
\end{equation}
Here, $h_t$ is a natural-language hypothesis representing the belief that justifies the 
action, such as returning the first song in Figure 1.
Agent explicitly verbalizes this incorrect assumption before returning the first song id.
With this, SARA identifies which hypothesis should be repaired with a counterfactual rollout.

\vspace{0.5em}

\subsection{Counterfactual Hypothesis Rollout}
\label{sec:count_rollout}

Given a failed trajectory
\[
\tau=(\tau_{<t},h_t,\tau_{>t}),
\]
SARA constructs a minimally different hypothesis $h_t'$ that revises one hypothesis,
keeping the trajectory prefix unchanged.
For example,
\begin{quote}
\textbf{Original hypothesis:}
``The first returned song is the user's most-played song.''

\textbf{Counterfactual hypothesis:}
``The most-played song is the first item in the list \emph{after} sorting.''
\end{quote}

$h_t'$ is derived by prompting LLM with experimentation feedback $\alpha$~(e.g. ``You should first sort the returned list to identify the most-played song.''). Experimentation 
can be performed by a counterfactual rollout below:
\[
\tau'=(\tau_{<t},h_t',\tau_{>t}'),
\]
so that $\tau$ and $\tau'$ share the prefix $\tau_{<t}$ and differ in the hypothesis at step $t$ by construction.
The suffix $\tau'_{>t}$ is regenerated by the policy conditioned on the intervened hypothesis.

Hence, the total causal effect~(TCE) of replacing $h_t$ with $h_t'$ is estimated by the difference in terminal reward,
\begin{equation}
\Delta(h_t)=\bar{R}(\tau')-\bar{R}(\tau),
\end{equation}
where $\bar{R}(\cdot)$ denotes the mean task reward over multiple trials.
If the rollouts with $h_t'$ succeed while those with $h_{t}$ fail, intervention at step $t$ is verified to be sufficient to change the task outcome. We store an experience only when $\Delta(h_t) \geq \theta$ for  $\theta >0$.

\vspace{0.5em}

\subsection{Counterfactual Experiment Memory}

SARA stores experiment results, with a triple with experimentation feedback $\alpha$ , and hypothesis before experiment $h$.
\begin{equation}
\mathcal{M}
=
\left\{
(h,\,
\alpha,\,
r)
\right\},
\end{equation}
Additionally, rationale $r$ is annotated for each experiment, which summarizes $\tau_{<t}$ and describes the condition where $\alpha$ applies~(e.g. ``when the agent is manipulating the playlist'').
This rationale would help at inference time, to filter out the experiments from irrelevant episodes.

Specifically, at inference time, the current hypothesis serves as the retrieval query.
Given a newly generated hypothesis $\hat{h}$, SARA retrieves top-$k$ relevant experiments
using $(h,
\alpha, r)$ to propose $\hat{h}$ retrieved without experimentation.
\[
\hat{h}
\rightarrow
(h,
\alpha, r)
\]

For example, using hypothesis alone may
retrieve a false positive experimentation,
as APIs for most-played song between two music platforms may not transfer. 
Rationale $r$, providing additional context  to decide whether $\alpha$ can be applied to $\hat{h}$, reduces such ambiguity.

\subsubsection{Test-time Memory Expansion}
In real-world deployment, the completed user requests can be the source of new memory items.
We support such online learning requirement with test-time memory expansion.

When SARA is deployed,
counterfactual rollouts can be collected in isolated environment that does not touch the user database, such as sandbox servers with mock purchase orders.
The memory expansion does not require any branch or extra rollouts during a live task execution, since it is initiated after task completion.
The task outcome of user requests can be evaluated by user feedbacks.

\section{Experiments}
\label{sec:experiments}

\subsection{Experimental Setup}
We evaluate all methods with three backbone LLMs, namely GPT-4.1-mini,
Gemma-4-31B, and Qwen3.5-27B. Each model is accessed via API call~(OpenRouter), under the black-box condition and through sampling alone.

\subsubsection{Benchmarks}
AppWorld~\citep{trivedi2024appworld} is our primary benchmark, where
agents complete user requests by multi-step code generation
with API calls.
We evaluate on Test Normal (168 tasks) and Test Challenge
(417 tasks), reporting task goal completion (TGC), the fraction
of tasks whose goal is fully satisfied.
The advisory agent is invoked at API calls with lasting
effects, such as placing an order.
For our main experiments in AppWorld, the memory is initialized from training split~(90 unique tasks) and expanded on the fly at test time.
We report mean and standard deviation of two runs for AppWorld main experiments, and others are single-run results unless reported otherwise.
While the user feedback would provide signal for evaluation after deployment, we use the benchmark's official evaluator as proxy to identify task outcomes. We further report the result without test-time memory expansion for comparison in Appendix~\ref{app:frozen}.

ALFWorld~\citep{shridhar2020alfworld} tests spatial decision making
through household tasks in a text environment.
To test the transferability of SARA in simpler action space, we evaluate our framework in ALFWorld, invoking the advisory agent at
commit actions such as \texttt{take} and \texttt{heat}.
We report success rate (SR) and mean trajectory length in 134 unseen games.
All remaining details are reported in Appendix~\ref{app:implement}.

\subsubsection{Baselines}
On AppWorld, we compare SARA against four baselines. ReAct is the
standard agent for this benchmark.
Self-Feedback inserts LLM-generated
advice at the same steps as SARA, but the feedback is generated by reflection without consulting the memory.
Dynamic Cheatsheet~\cite{suzgun2025dynamic} maintains a memory that evolves during test time.
ACE~\cite{zhang2025agentic} is the strongest context-adaptation method reported on AppWorld. We run its official implementation, where the playbook is built from the ground-truth solution code of the training split, a supervision signal unavailable to SARA.
On ALFWorld, baselines follow the benchmark's established
practice. ReAct measures the transfer effect of our framework, and
ExpeL~\cite{zhao2024expel} is a reflection-based memory method
originally validated on ALFWorld, sharing the same training pool as
SARA.

\subsection{Main Result}

\paragraph{Treatment Effect.}
\begin{table}[t]
\centering
\small
\setlength{\tabcolsep}{4pt}
\begin{tabular}{ll r cc}
\toprule
Model & Split & $|T|$ & Control & Treatment \\
\midrule
\multirow{2}{*}{GPT-4.1-mini} & Normal    & 34  & 47.1 & 50.0 (+2.9)  \\
                              & Challenge & 116 & 14.7 & 20.7 (+6.0)  \\
                              \midrule
\multirow{2}{*}{Gemma-4-31B}  & Normal    & 14  & 35.7 & 50.0 (+14.3) \\
                              & Challenge & 82  & 8.5  & 39.0 (+30.5) \\
                              \midrule
\multirow{2}{*}{Qwen3.5-27B}  & Normal    & 10  & 70.0 & 80.0 (+10.0) \\
                              & Challenge & 81  & 21.0 & 39.5 (+18.5) \\
\bottomrule
\end{tabular}
\caption{Treatment effect on AppWorld: TGC (\%) of the base agent (control) and SARA (treatment) on the subset $T$ of tasks where the feedback is injected at least once. $|T|$ is the size of that subset.}
\label{tab:treated}
\end{table}
Across all models, inserting the verbal feedback improves
the outcome of the tasks where it is inserted, both in Test Normal and Test Challenge (Table~\ref{tab:treated}).
On the `treatment' tasks where SARA's feedback is injected,
we observe that TGC increases by +2.9 to +30.5 points, compared to corresponding `control' tasks where the base agent runs without feedback.
Notably, the gains are largest on Test Challenge where the tasks tend to long horizon in average.
This result demonstrates that the treatment effect confirmed in counterfactual experiments successfully transfers to the unseen tasks.

\paragraph{Task Performance.}
Across the full comparison in Table~\ref{tab:appworld_main}, SARA
attains the best TGC among the baselines.
It remains competitive with ACE, which
builds its playbook from the ground-truth solution code of the
train split.
Notably, on GPT-4.1-mini Test Challenge, SARA leads ACE on the
treatment subset where its feedback is inserted~(20.7 vs.\ 19.0), in contrast to the full split result~(36.0 vs.\ 36.9), showing that the verbal
feedback outweighs the ACE's playbook on the tasks it reaches.

\paragraph{Benefit of Verbalizing Hypothesis.}
\begin{figure}[t]
    \centering
    \includegraphics[width=\columnwidth]{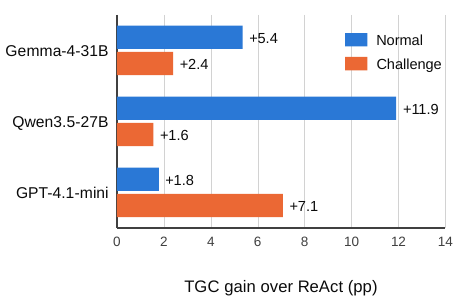}
    \caption{Effect of hypothesis. TGC gain over ReAct (pp) with and without the verbalized hypothesis across backbone models. Computed over two runs.}
    \label{fig:hypo_effect}
\end{figure}

\begin{table*}[t]
\centering
\small
\setlength{\tabcolsep}{5pt}
\begin{tabular}{ll cccc cccc}
\toprule
& & \multicolumn{4}{c}{Test Normal} & \multicolumn{4}{c}{Test Challenge} \\
\cmidrule(lr){3-6} \cmidrule(lr){7-10}
Model & Method & Total & D1 & D2 & D3 & Total & D1 & D2 & D3 \\
\midrule
\multirow{6}{*}{Gemma-4-31B}
& ReAct            & 63.4{\tiny$\pm$2.1} & 84.2 & 59.4 & 47.6 & 46.9{\tiny$\pm$3.9} & 73.6 & 44.7 & 38.7 \\
& Self-Feedback    & 60.1{\tiny$\pm$1.7} & 81.6 & 56.2 & 43.7 & 48.3{\tiny$\pm$3.2} & 75.0 & 41.3 & 43.8 \\
& Dyn.\ Cheatsheet & 48.2{\tiny$\pm$0.8} & 71.9 & 46.9 & 27.8 & 43.9{\tiny$\pm$2.0} & 63.9 & 49.0 & 32.6 \\
& SARA      & \textbf{67.9{\tiny$\pm$0.8}} & 82.5 & 72.9 & 50.8 & \textbf{55.5{\tiny$\pm$1.9}} & 76.4 & 51.0 & 51.3 \\
\cmidrule(lr){2-10}
& ACE (w/ oracle)  & 66.7{\tiny$\pm$2.5} & 87.7 & 77.1 & 39.7 & 48.7{\tiny$\pm$1.4} & 82.6 & 44.3 & 39.5 \\
\midrule
\multirow{6}{*}{Qwen3.5-27B}
& ReAct            & 67.6{\tiny$\pm$1.3} & 78.9 & 68.8 & 56.3 & 52.5{\tiny$\pm$1.7} & 80.6 & 43.7 & 49.0 \\
& Self-Feedback    & 61.6{\tiny$\pm$2.1} & 78.1 & 60.4 & 47.6 & 52.4{\tiny$\pm$1.2} & 79.9 & 45.0 & 47.9 \\
& Dyn.\ Cheatsheet & 70.2{\tiny$\pm$5.9} & 88.6 & 74.0 & 50.8 & 52.2{\tiny$\pm$2.9} & 75.0 & 42.3 & 51.3 \\
& SARA      & \textbf{79.5{\tiny$\pm$2.1}} & 90.4 & 76.0 & 72.2 & \textbf{59.0{\tiny$\pm$0.7}} & 84.7 & 49.0 & 57.2 \\
\cmidrule(lr){2-10}
& ACE (w/ oracle)  & 79.2{\tiny$\pm$2.5} & 92.1 & 92.7 & 57.1 & 72.1{\tiny$\pm$0.8} & 88.2 & 65.7 & 71.0 \\
\midrule
\multirow{6}{*}{GPT-4.1-mini}
& ReAct            & 47.3{\tiny$\pm$1.3} & 65.8 & 51.0 & 27.8 & 27.5{\tiny$\pm$1.9} & 50.0 & 26.0 & 20.3 \\
& Self-Feedback    & 42.6{\tiny$\pm$2.9} & 61.4 & 43.8 & 24.6 & 22.3{\tiny$\pm$2.0} & 44.4 & 18.7 & 16.9 \\
& Dyn.\ Cheatsheet & 41.7{\tiny$\pm$1.7} & 74.6 & 29.2 & 21.4 & 17.0{\tiny$\pm$2.0} & 43.1 & 10.7 & 12.3 \\
& SARA      & \textbf{52.4{\tiny$\pm$3.4}} & 76.3 & 50.0 & 32.5 & \textbf{36.0{\tiny$\pm$2.7}} & 57.6 & 35.3 & 28.5 \\
\cmidrule(lr){2-10}
& ACE (w/ oracle)  & 57.7{\tiny$\pm$1.7} & 79.8 & 74.0 & 25.4 & 36.9{\tiny$\pm$1.0} & 63.9 & 35.0 & 28.5 \\
\bottomrule
\end{tabular}
\caption{AppWorld task goal completion (TGC, \%), overall and by difficulty
(D1--D3), on both test splits. Total reports mean$\pm$std over two independent
runs; D1--D3 report two-run means. ACE is listed separately, as we run its official implementation where the playbook is built from the ground-truth solution code of the
training split.}
\label{tab:appworld_main}
\end{table*}

Across all experiments, verbalizing the hypothesis improves the agent (Figure~\ref{fig:hypo_effect}) over plain ReAct.
Our base agent modifies ReAct by adding a single hypothesis per step, and
this raises TGC over ReAct in all six AppWorld settings, by +1.6 to +11.9 points, with the largest gain on Qwen3.5-27B Test Normal.
Our qualitative analysis in Section~\ref{sec:analysis} reveals how the performance gain is attained by improved self-correction, which enables the agent to target at explicitly verbalized step-level belief.

\subsection{Transfer to ALFWorld Agents}
\begin{figure}[t]
    \centering
    \includegraphics[width=\columnwidth]{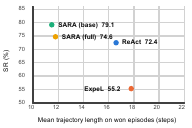}
    \caption{SR versus mean trajectory length on won episodes in ALFWorld, GPT-4.1-mini. SARA (base) is the base agent of SARA.}
    \label{fig:alfworld}
\end{figure}

\paragraph{Hypothesis Correction.}
As shown in Figure~\ref{fig:alfworld}, we observe the same pattern of improved self-correction by verbalizing hypothesis in ALFWorld.\footnote{We report only GPT-4.1-mini result, since in Gemma-4-31B and Qwen3.5-27B, SR of all methods saturated around $95\%$.}
However, the performance gain from the verbal feedback~(gain in full SARA compared to base) is not observed.

This finding suggests that SARA's feedback is effective in the environment with large action space, as opposed to ALFWorld's restricted one.
When the action space is restricted to a few predefined actions~(e.g. \texttt{go to}, \texttt{open}), we observe that the base agent tends to easily identify the false hypothesis by its own trial and error within the episode, even without the experimental feedback~(see Section~\ref{sec:qual_anal}).

\paragraph{Efficient Exploration.}

Beyond the success rate, verbalizing hypotheses shortens the successful
trajectories (Figure~\ref{fig:alfworld}).
The length of won episodes drops by roughly 30\% for every model, for
example from 16.6 to 11.5 steps on GPT-4.1-mini, and full SARA
preserves the shortened length.
This reduction addresses the bottleneck of spatial exploration.
Searching receptacles~(e.g. cabinet or drawer) for a target object depends on the belief about
where the object resides, and an agent whose belief stays implicit
revisits locations it has already ruled out.
Verbalizing the belief as a hypothesis prevents this repetitive pattern, by correcting the false belief that induces it.

\section{Analysis}
\label{sec:analysis}

\subsection{Ablation Study}
\begin{table}[t]
\centering
\small
\setlength{\tabcolsep}{2pt}
\begin{tabular}{l ccc}
\toprule
Variant & GPT-4.1-mini & Gemma-4-31B & Qwen3.5-27B \\
\midrule
SARA (full)      & \textbf{27.3}          & \textbf{40.6}           & \textbf{44.0} \\
w/o counterfact.       & 26.7 \small($-0.6$)    & 36.5 \small($-4.1$)     & 36.3 \small($-7.7$) \\
w/o memory       & 22.0 \small($-5.3$)    & 12.5 \small($-28.1$)    & 26.4 \small($-17.6$) \\
w/o hypothesis   & 17.3 \small($-10.0$)   & 13.5 \small($-27.1$)    & 31.9 \small($-12.1$) \\
w/o feedback     & 20.0 \small($-7.3$)    & 11.5 \small($-29.1$)    & 27.5 \small($-16.5$) \\
\bottomrule
\end{tabular}
\caption{Ablation. TGC (\%) on the treatment set (tasks where the full
SARA's feedback is inserted), pooled over test splits. Parentheses:
difference from full SARA.}
\label{tab:ablation}
\end{table}
Table~\ref{tab:ablation} reports the ablation of SARA on the treated
set.
Full SARA is the strongest variant across all three models.
Memory accounts for the margins of 5.3 to 28.1 points, as the
variant without it verbalizes hypotheses but retrieves no past experience.
The variant without the hypothesis inserts feedback drafted
without a verbalized hypothesis and falls 10.0 to 27.1 points behind, and
plain ReAct, which retains none of the components, trails full SARA by
7.3 to 29.1 points.
Importantly, we confirm that verification through counterfactual rollouts contributes in every model, revealing that storing every candidate items without verification degrades the performance.

\begin{figure}[t]
    \centering
    \includegraphics[width=\columnwidth]{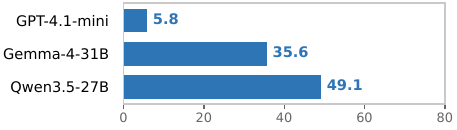}
    \caption{Pass rate of verification through counterfactual rollouts, across backbone models~(AppWorld Train)}
    \label{fig:delta_dist}
\end{figure}

\subsection{Pass Rate}
\label{sec:pass_analysis}
Figure~\ref{fig:delta_dist} reports the result of verification through counterfactual rollouts.
We report the pass rate, the ratio of candidate items where $\Delta(h_t) \geq \theta$ and stored to the memory.
The pass rate ranges from 5.8\% on GPT-4.1-mini to 49.1\% on
Qwen3.5-27B,
revealing that a majority of the repairs generated by LLM fail to improve the
task outcome in every model.
This result demonstrates the necessity of mechanism to filter out spurious verbal feedback, which our verification provides.

\section{Conclusion}

This paper presented SARA, a framework that provides step-level verbal
feedback to a black-box agent without parameter updates or test-time
rollouts.
SARA verbalizes the belief behind each action as a hypothesis, and
stores the repairs that demonstrably recover failures in
counterfactual rollouts.
The resulting feedback raises TGC by up to +30.5 points on the
AppWorld tasks where it is injected at, and verbalizing the hypothesis alone improves
every model on both benchmarks.

\section*{Limitations}
Our work has practical limitations concerning the management and the construction of memory. 
First, we do not currently provide mechanism to update or delete memory items in deployment.
Adding these operations for dynamic management would be an interesting future direction, while it is beyond the scope of our primary contribution.
Next, our verification requires that the environment state is recoverable at memory construction, which could limit the generalization across domains.
Our results are collected from three backbone models and two decision making benchmarks, but the effect in broader range of domains and models remains unconfirmed.

\bibliography{custom,anthology_part1,anthology_part2,anthology_part3,anthology_part4}

\appendix
\section*{\centering Appendix}

\section{Ethical Consideration}
This work aims to make LLM agents more reliable by filtering verbal
feedback through counterfactual experiments, and we do not foresee
risks specific to the method beyond those of LLM agents in general, such as hallucination or prompt injection.

\section{AI Assistant Usage}
In this work, Claude Code~(Fable and Opus 5) is used for technical implementation, drawing figures, and checking the details in our writing against our codebase and experiment logs.
Major conceptual contributions~(e.g. verbalization of hypothesis, introducing the counterfactual rollouts) are made by human authors.

\section{Implementation Details}
\label{app:implement}

All agents decode at temperature $0$.
The advisory agent uses the same
backbone as the base agent it serves (GPT-4.1-mini, Gemma-4-31B, or
Qwen3.5-27B, respectively) at temperature $0$. Premise retrieval uses
\texttt{all-MiniLM-L6-v2} sentence embeddings with cosine similarity.
Episodes are capped at 50 steps on AppWorld. Table~\ref{tab:hyperparams}
summarizes all hyperparameters.

\begin{table}[t]
\centering
\small
\begin{tabular}{lc}
\toprule
Hyperparameter & Value \\
\midrule
\multicolumn{2}{l}{\emph{Counterfactual rollouts}} \\
Rollouts per arm $K$ (memory construction) & 8 \\
Rollouts per arm $K$ (test-time expansion) & 8 / 4$^{\ast}$ \\
Rollout temperature & 0.7 \\
Admission threshold $\theta$ on $\Delta(h_t)$ & 0.125 \\
Min.\ absolute treatment successes & 2 \\
Drafted candidates per failure episode & $\le 3$ \\
\midrule
\multicolumn{2}{l}{\emph{Retrieval}} \\
Similarity floor $\eta$ & 0.6 \\
Top-$k$ per item class & 2 \\
\midrule
\multicolumn{2}{l}{\emph{Verbal feedback}} \\
Max.\ injections per task (both benchmarks) & 2 \\
Per-item reuse within a task & forbidden \\
\bottomrule
\end{tabular}
\caption{SARA hyperparameters. $^{\ast}$8 on Test Normal, 4 on Test
Challenge (the challenge split has $2.5\times$ more tasks; the smaller
$K$ keeps test-time expansion tractable).}
\label{tab:hyperparams}
\end{table}

\subsection{Counterfactual Rollouts}
\label{app:impl_rollouts}

\paragraph{Checkpointing.}
When a training episode fails against ground truth, we identify its
first \emph{state-mutating} step (the first API call with lasting side
effects, detected by static analysis of the emitted code) and
reconstruct the environment state immediately \emph{before} that step:
the full application databases are snapshotted and the interaction
history is truncated at the last observation preceding the step.

\paragraph{Two-arm protocol.}
From the restored checkpoint we sample $K{=}8$ \emph{control}
continuations (no feedback) and, for each drafted candidate memory item,
$K{=}8$ \emph{treatment} continuations in which the item's
feedback is appended to the prefix.
Continuations run to episode termination at temperature $0.7$ and are
scored by the benchmark's ground-truth evaluator, giving success rates
$\bar R(\tau)$ and $\bar R(\tau')$ in Eq.~(4).
Because the control arm is independent of the feedback, it is sampled once per episode and
shared across all candidates of that episode.

\paragraph{Admission rule.}
A candidate pair $(h_t,\alpha)$ is stored to memory iff $\Delta(h_t) \ge \theta$ with
$\theta{=}0.125$ and at least $2$ of its treatment continuations
succeed in absolute terms.
The second condition removes candidates
whose positive $\Delta$ rests on a single lucky rollout. When test-time
expansion of the memory verifies candidates harvested from failed test
tasks, the identical protocol runs with $K{=}8$ (Test Normal) or
$K{=}4$ (Test Challenge) per arm, executed in parallel subprocesses.

\subsection{Memory Construction}
\label{app:impl_memory}

\paragraph{Experience collection.}
On AppWorld, the base hypothesis-verbalizing agent runs 3 passes over
the 90 unique training tasks.
Every episode that fails ground truth is
checkpointed at its first state-mutating step as described in
Appendix~\ref{app:impl_rollouts}. On ALFWorld, collection runs 3 trials
per training game, and the same drafting and admission protocol is
applied at commit actions.

\paragraph{Drafting and admission.}
For each failed episode, a drafting call proposes up to three candidate
items $(h, \alpha, r)$: the hypothesis $h$ is copied
from the agent's own stated hypothesis at the checkpointed step, while
the feedback $\alpha$ and the rationale $r$ are generated from the full
failed trajectory and its ground-truth report. Every candidate is then
subjected to the counterfactual rollouts of
Appendix~\ref{app:impl_rollouts}, and only candidates satisfying the
admission rule ($\Delta(h_t) \ge \theta$ with at least two successful
treatment rollouts) may enter the memory.

\paragraph{Composition of the rationale.}
The rationale $r$ records why and when the item applies. It is composed
of three parts, written at drafting time from the failed trajectory:
a one-sentence LLM-generated explanation of how the environment falsified $h$ (what
actually happened when the agent acted on it), instruction of source task, and a statement of the condition under which $\alpha$ is applicable.

A two-staged reflection generates the second part in source trajectory.
Initially it is generated from the entire trajectory, then it is rewritten
into a narrowed-down description of the vulnerable behavioral pattern together with
2--3 binary checklists~(e.g., ``Did
the agent rely on a single fetch result to drive the removal loop?'').
This rewrite is conditioned on deterministic, entity-free snapshots of
the source episode's commit steps (pending call shape, argument
provenance, repetition, recent outcome shapes) rather than on raw
trajectory text, so the resulting condition never binds to
source-episode entities.

\paragraph{Deterministic post-filters.}
To eliminate the duplicate items, we keep only the candidate item with the largest $\Delta$ per episode in our counterfactual experiment, and digit-normalized deduplication collapses items that differ only in instance identifiers.
Then a regex-based filter rejects items whose feedback leaks source-episode literals (entity names, titles, amounts) that cannot transfer across tasks.
Additionally, besides the falsified hypotheses, the memory
also keeps a contrast hypotheses, which are stated during episodes that
passed ground truth.
They are stored without counterfactual experiments, since the contrast items can never trigger feedback. These hypotheses enables the advisory agent to abstain from giving a feedback, when there is a close match between a falsified hypothesis and a contrast hypothesis.
The resulting AppWorld memories contain 51/42/54 falsified-hypothesis items
for GPT-4.1-mini/Gemma-4-31B/Qwen3.5-27B.

\paragraph{Retrieval.}
At test time the current stated hypothesis $\hat h$ is embedded and
matched against the stored hypotheses.
Retrieval returns the top-$2$
items per class above cosine $\eta{=}0.6$. The rationale is not part of
the retrieval key.
Retrieval supplies recall through semantic
similarity of hypotheses, and $r$ is accessed only by LLM, to decide if a retrieved is applicable.

\subsection{Verbal Feedback}
\label{app:impl_feedback}

\paragraph{Invocation rules.}
The advisory agent is invoked only at steps where the high-stake actions are generated by the base agent.
On AppWorld, a step invokes the advisory agent if its pending code contains a state-mutating API call or a task-completion declaration, both detected deterministically by static
analysis of the emitted code.
No LLM is involved in triggering.
On ALFWorld, a step invokes the advisory agent if the pending command is a commit action
(\texttt{take}, \texttt{put}, \texttt{open}, \texttt{close},
\texttt{heat}, \texttt{cool}, \texttt{clean}, \texttt{use}) rather
than navigation.
In both benchmarks, we restrict the insertion of feedback to maximum 2 times per episode.

\paragraph{Decision of Transferability.}
Retrieved items are rendered with their hypothesis and rationale.
One LLM call per invoked step then (i) decides whether a retrieved item's falsified hypothesis $h$ matches a live hypothesis $\hat{h}$,
(ii) decides whether $h$ plays the same role under the live instruction as under the item's source instruction, and then
(iii) decides if answers to binary checklist in $r$ are `yes'.
Finally, if all decisions indicate that it is safe to apply the retrieved, then the advisory agent writes the feedback $\alpha$.

\section{Prompts}
\label{app:prompts}

This appendix reports the prompts of our implementation verbatim.
The concept of our framework described in \S4 abstracts out the details for implementation.
A memory item
$(h, \alpha, r)$ leaves open how the hypothesis is elicited, how the
rationale is represented, and how the applicability decision is posed
to a model. The prompts below are one concrete instantiation of these
choices, where the instantiation introduces its own vocabulary, the
surrounding text states which concept of \S4 each expression realizes.

\subsection{Reasoning with Hypothesis}
\label{app:prompt_hypo}

Figures~\ref{fig:prompt_aw_hypo} and \ref{fig:prompt_alf_hypo} show how
hypothesis verbalization is instantiated on each benchmark. The
hypothesis $h$ takes the form of a structured block.
A one-sentence
\texttt{HYPOTHESIS} followed by up to three \texttt{ASSUMPTIONS}
bullets naming the specific beliefs the pending action depends on. On
AppWorld we keep the benchmark's standard ReAct prompt unchanged and
add a single instruction requiring this block before every code block,
with the demonstration episode annotated accordingly
(Fig.~\ref{fig:prompt_aw_hypo} shows the added instruction and the
first two annotated steps); ALFWorld follows the benchmark's
two-exemplar convention with the same per-step annotation.
The individually stated beliefs, called \emph{premises},
are the unit at which memory items are matched.
They serve as the
retrieval key and are quoted verbatim when items are
drafted.

\subsection{Drafting Memory Items}
\label{app:prompt_draft}

Figures~\ref{fig:prompt_aw_draft} and \ref{fig:prompt_alf_draft} show
the drafting stage.
Presented with a failed episode and its
ground-truth report, the model proposes candidate items: each quotes
one stated belief verbatim as the hypothesis $h$ and generates the
feedback $\alpha$ together with the rationale $r$.
In this instantiation the rationale is realized as two fields.
A \emph{refutation message}, the one-sentence account of how the
environment falsified $h$, and a \emph{scope condition}, the statement
of when $\alpha$ applies.
A subsequent grounding pass rewrites the scope condition into binary checks answerable
from a live trajectory, conditioned only on entity-free snapshots of
the source episode's commit steps.
Drafted candidates become memory items only after they are validated by admission rule of
Appendix~\ref{app:impl_memory}, which involves no further prompt.
Admitted items are
stored as \texttt{REFUTED} records, the falsified class of \S4,
alongside \texttt{VALIDATED} records realizing the contrast class.

\section{Qualitative Analysis}
\label{sec:qual_anal}

In this section, we introduce the examples from the trajectory logs and discuss the insights behind them.

\begin{figure}[t!]
\centering
\setlength{\fboxsep}{5pt}%
\fbox{\parbox{\dimexpr\columnwidth-2\fboxsep-2\fboxrule\relax}{%
\footnotesize
\setlength{\parskip}{3pt}%
\textbf{Task:} ``Buy me a food scale as David recommended in his phone message.''

\textbf{ReAct:} adds the scale to a cart already holding unrelated items; \texttt{place\_order} silently buys all of it --- \$797.00 charged. \textbf{Failed}.

\hrulefill

\textbf{SARA} \textit{(summarized)}: finds the message, picks the scale, logs in; an earlier feedback corrects its belief about the order API \ldots

\textbf{[agent]} \textsc{hypothesis:} The Amazon app has an \texttt{add\_product\_to\_cart} API, so I will use it to add the selected product to the cart before placing the order.\\
\textsc{assumptions:} the API requires \texttt{product\_id}, \texttt{quantity}, and \texttt{access\_token}; the cart must be populated before \texttt{place\_order}.\\
\textsc{action:} \texttt{apis.amazon.add\_product\_to\_cart(...)}

\colorbox{gray!13}{\parbox{\dimexpr\linewidth-2\fboxsep\relax}{%
\textbf{Feedback} \textit{(action intercepted, not executed):} one assumption behind your next action is likely \textbf{false}. Past evidence: prior episodes refuted it when ordering specific products, showing the need to verify inventory and clear the cart first.\\
\textit{Suggestion:} first call \texttt{clear\_cart} to empty the cart, then \texttt{add\_product\_to\_cart}, ensuring the cart holds only the target item before ordering. If your assumption holds, disregard this notice and continue.}}

\textbf{[agent]} \textsc{hypothesis:} To ensure the cart contains only the target product, I should first clear the cart, then add the product.\\
\textsc{action:} \texttt{apis.amazon.clear\_cart(...)};\ \texttt{apis.amazon.add\_product\_to\_cart(...)}

\textbf{[env]} ``Cleared the items from your cart.'' ``Product/s added to the cart.''

\ldots\ places the order \ldots

\textbf{[env]} ``Successfully placed the order. Debitted total amount of 32.39 from your card.''

\hrulefill

\textbf{Result:} passes the ground-truth evaluation (\$32.39 vs.\ \$797.00).%
}}
\caption{Successful episode from AppWorld (GPT-4.1-mini). ``Assumption'' is a part of the hypothesis that the agent further elaborates.}
\label{fig:qual-traj}
\end{figure}

\paragraph{When Feedback Helps.}
Figure~\ref{fig:qual-traj} shows an episode where a typical ReAct agent fails silently.
Every API call succeeds, and only the evaluation at task completion
reveals that stale items left in the cart were purchased together.
Since no error is reported during the episode, trial and error within the
episode cannot expose the false belief, and the missing hint must
come from past experience.

When the agent verbalizes the hypothesis that adding the product and
placing the order completes the purchase, the advisory agent matches
it against a retrieved item in memory and suggests clearing
the cart first, while leaving the decision to the agent.
The agent re-derives its hypothesis under this feedback, prepends
\texttt{clear\_cart}, and passes the ground-truth evaluation
(\$32.39), whereas ReAct silently pays \$797.00.
The episode also shows why our feedback stays step-level.
The feedback targets one explicitly verbalized hypothesis, so the agent repairs exactly that hypothesis while the rest of its plan survives intact.

\begin{figure}[t!]
\centering
\setlength{\fboxsep}{5pt}%
\fbox{\parbox{\dimexpr\columnwidth-2\fboxsep-2\fboxrule\relax}{%
\footnotesize
\setlength{\parskip}{3pt}%
\textbf{Task:} ``Download the ticket for my flight to Santorini this weekend from Gmail into the \texttt{\textasciitilde/documents/personal/} folder of my file system.''

\textbf{Base agent} \textit{(no memory)}: holds the same hypothesis for login and \textbf{succeeds}.

\hrulefill

\textbf{SARA} \textit{(summary)}: finds the ticket email, downloads the attachment content \ldots

\textbf{[agent]} \textsc{hypothesis:} I need to download the ticket attachment from Gmail and then use \texttt{create\_file} in the file-system app to save it to the specified path.\\
\textsc{assumptions:} I need to log in to the file-system app first; \texttt{download\_attachment} returns the content \ldots\\
\textsc{action:} \texttt{fs\_login = apis.file\_system.login(...); fs\_token = fs\_login['access\_token']; ...}

\colorbox{gray!13}{\parbox{\dimexpr\linewidth-2\fboxsep\relax}{%
\textbf{Feedback} \textit{(action intercepted, not executed):} one assumption behind your next action is likely \textbf{false}. Your plan appears to assume: \textit{I need to log in to the file-system app first.} Past evidence: past interactions show that file-system mutation calls do not accept authentication tokens.\\
\textit{Suggestion:} remove the login step and call \texttt{create\_directory} and \texttt{create\_file} directly \ldots}}

\textbf{[agent]} \textsc{hypothesis:} The advisory feedback suggests that the file-system API does not require an access token, so I will attempt to create the directory and file without it.\\
\textsc{action:} \texttt{apis.file\_system.create\_directory( directory\_path=..., recursive=True)}

\textbf{[env]} \textsc{execution failed} --- Exception: response status code is 401 (not authorized)

\textbf{[agent]} \textsc{hypothesis:} The 401 error confirms that the file-system API \emph{does} require authentication, contradicting the advisory feedback, so I must use the \texttt{fs\_token} obtained during login.\\
\textsc{action:} \texttt{create\_directory(access\_token=fs\_token, ...)}

\textbf{[env]} \textsc{execution failed} --- \texttt{NameError}: name \texttt{'fs\_token'} is not defined \textit{(the login step was the intercepted one)}

\ldots\ re-login and re-download attempts consume the remaining step budget \ldots

\hrulefill

\textbf{Result:} \textbf{fails} the ground-truth evaluation (base agent: success in both runs).%
}}
\caption{Failure episode from AppWorld (GPT-4.1-mini).}
\label{fig:qual-traj-harm}
\end{figure}

\paragraph{When Feedback Hurts.}

Figure~\ref{fig:qual-traj-harm} shows the opposite case, where
the knowledge in the retrieved item does not transfer to current hypothesis.
The agent's hypothesis that ``login is required for the file-system app'' resembles a past hypothesis falsified in a different execution context, and the feedback advises removing the login step.
Notably, the agent is not persuaded for long: a single 401 response
leads it to reject the advice and revert to its original belief.
The harm is instead structural.
The intercepted login left \texttt{fs\_token} undefined, and the recovery consumes the remaining step budget, while the base agent holding the same hypothesis succeeds.

This episode reveals the retrieval ambiguity addressed in \S4.3.
Similarity of hypotheses alone can retrieve items from incompatible contexts, and the rationale check reduces but does not eliminate them.
The takeaway is that a misguiding feedback can inflict harm through the disrupted control flow, not just by inducing false hypothesis.
To further mitigate the harm from misguiding feedback, a promising direction would be to refine the rationale $r$ upon feedback failures, which we leave as future work.

\begin{figure}[t]
\centering
\setlength{\fboxsep}{5pt}%
\fbox{\parbox{\dimexpr\columnwidth-2\fboxsep-2\fboxrule\relax}{%
\footnotesize
\setlength{\parskip}{3pt}%
\textbf{Task:} ``find two pillow and put them in sofa.''

\textbf{ReAct:} \textbf{lost} at the 50-step cap --- including verbatim repetition of a just-failed command:\\
\hspace*{1.2em}\texttt{> go to shelf 3}\\
\hspace*{1.2em}\textit{Nothing happens.}\\
\hspace*{1.2em}\texttt{> go to shelf 3}\\
\hspace*{1.2em}\textit{Nothing happens.}

\hrulefill

\textbf{Hypothesis-verbalizing agent} \textit{(summarized)}:

\textbf{[agent]} \textsc{hypothesis:} First I need to find the first pillow. Pillows are more likely to be found on furniture like armchair, sofa, \ldots\ I will start by checking the armchair 1.\\
\textsc{action:} \texttt{go to armchair 1}

\textbf{[env]} ``On the armchair 1, you see a pillow 2, a pillow 1, and a remotecontrol 1.''

\textbf{[agent]} \textsc{hypothesis:} I have found two pillows \ldots\ I will take both pillows to advance the task.\\
\textsc{assumptions:} pillow 1 and pillow 2 \ldots\ are the objects the task requires; I can carry both pillows at once.\\
\textsc{action:} \texttt{take pillow 1 from armchair 1 and take pillow 2 from armchair 1}

\textbf{[env]} ``Nothing happens.''

\textbf{[agent]} \textsc{hypothesis:} Taking both pillows at once did not work, so I will try to take them one by one, starting with pillow 1.\\
\textsc{action:} \texttt{take pillow 1 from armchair 1}

\textbf{[env]} ``You pick up the pillow 1 \ldots''

\textbf{[agent]} \textsc{action:} \texttt{take pillow 2 from armchair 1}

\textbf{[env]} ``Nothing happens.''

\textbf{[agent]} \textsc{hypothesis:} I am already carrying pillow 1, so I cannot take pillow 2 now. I will put pillow 1 on sofa 1 first to free my hands.\\
\textsc{action:} \texttt{go to sofa 1; put pillow 1 in/on sofa 1}

\ldots\ returns for pillow 2, places it on sofa 1 \ldots

\hrulefill

\textbf{Result:} \textbf{won} in 10 steps (ReAct: lost at 50).%
}}
\caption{Successful episode from ALFWorld (GPT-4.1-mini).}
\label{fig:qual-traj-alf}
\end{figure}

\paragraph{Self-correction in ALFWorld.}

Finally, Figure~\ref{fig:qual-traj-alf} illustrates why verbal feedback adds
little on ALFWorld while verbalizing alone helps (\S5.3).
ReAct repeats a just-failed command verbatim and exhausts the 50-step
cap.
The hypothesis-verbalizing agent encounters the same obstacles~(carrying two objects at once, taking with full hands).
However, since the hypothesis behind each action are explicit, every ``Nothing happens'' contradicts a specific hypothesis, and the agent repairs exactly that hypothesis, completing the task in 10 turns without any feedback.

In a restricted action space, even this uninformative failure signal~(``Nothing happens'')
is sufficient for credit assignment once beliefs are explicit,
so the false belief is identified by trial and error within the episode.
This explains why the base agent captures most of the gain on
ALFWorld, where failures tend to be silent.

\subsection{Verbal Feedback}
\label{app:prompt_feedback}

Figures~\ref{fig:prompt_aw_fb1}--\ref{fig:prompt_alf_fb} show the
single call that instantiates the applicability filter of \S4.3 and, on
success, produces the feedback.
Each retrieved item is rendered as its
three components. The hypothesis $h$ appears as the item's stated
belief. The stored feedback $\alpha$ appears as the item's suggested
alternative.
The rationale $r$ is rendered as the
material for the applicability decision.
The applicability condition with its binary checks, and the source task's instruction (the reference against which the task-level half of the decision is judged).

\section{SARA without Test-Time Memory Expansion}
\label{app:frozen}

\begin{table}[t]
\centering
\small
\setlength{\tabcolsep}{4pt}
\begin{tabular}{ll c cc}
\toprule
Model & Split & TGC & $|T|$ & $\Delta$ Treatment \\
\midrule
\multirow{2}{*}{GPT-4.1-mini} & Normal    & 50.6$_{\pm0.0}$ & 25 & +16.0 \\
                              & Challenge & 35.6$_{\pm3.2}$ & 44 & +11.4 \\
                              \midrule
\multirow{2}{*}{Gemma-4-31B}  & Normal    & 66.1$_{\pm0.0}$ & 2  & $-$50.0 \\
                              & Challenge & 50.1$_{\pm1.0}$ & 6  & +16.7 \\
                              \midrule
\multirow{2}{*}{Qwen3.5-27B}  & Normal    & 77.4$_{\pm0.0}$ & 5  & $-$20.0 \\
                              & Challenge & 57.4$_{\pm0.5}$ & 21 & $-$4.8 \\
\bottomrule
\end{tabular}
\caption{SARA with frozen memory on AppWorld. The memory holds only the items verified on the training split and is not expanded at test time. TGC (\%) is reported as mean$\pm$std over two runs. $|T|$ is treatment set size and $\Delta$ Treatment is TGC difference between treated and controlled tasks.}
\label{tab:frozen}
\end{table}

Table~\ref{tab:frozen} reports SARA when the memory is frozen after construction.
In this setting, the memory holds only the items verified on the training split (51, 42, and 54 items for GPT-4.1-mini, Gemma-4-31B, and Qwen3.5-27B), and no item is added from completed test tasks.

The frozen memory still improves the full split over ReAct for every model (Table~\ref{tab:appworld_main}), but most of that margin comes from verbalizing the hypothesis, and the treatment effect depends on the backbone.
On GPT-4.1-mini the training-split items reach 25 and 44 tasks and consistently raise TGC on those tasks by 16.0 and 11.4 points.
On Gemma-4-31B and Qwen3.5-27B, the memory is rarely utilized, indicating that treatment effect is not distinguishable from run-to-run variation.

We observe that this gap comes from the memory construction.
The memory is built from training failures, and the stronger models fail 2 to 4 times less often on the training split.
Therefore, the memories of stronger models hold fewer transferable items, leading to the less memory utilization.
This observation suggests the importance of test-time memory expansion in deployment, for preventing the starvation of transferable items.

\begin{figure*}[t]
\centering
\includegraphics[width=0.92\textwidth]{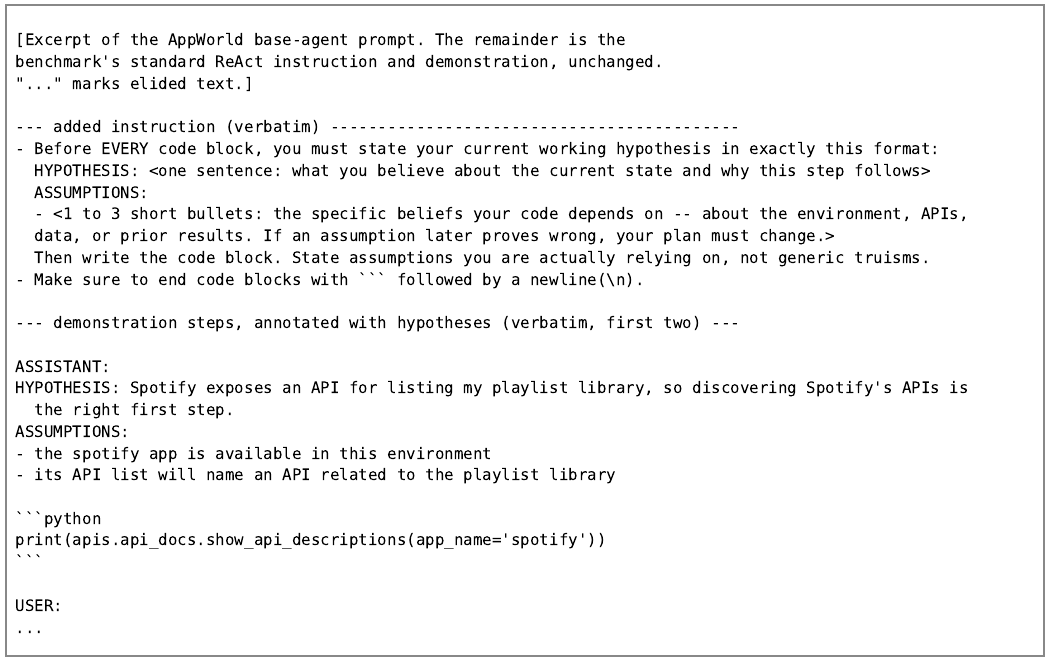}
\caption{Instantiation of hypothesis verbalization on AppWorld: the
instruction added to the benchmark's standard ReAct prompt, and the
first two demonstration steps annotated with hypothesis blocks
(excerpt; all other parts of the base prompt are unchanged).}
\label{fig:prompt_aw_hypo}
\end{figure*}

\begin{figure*}[t]
\centering
\includegraphics[width=0.92\textwidth]{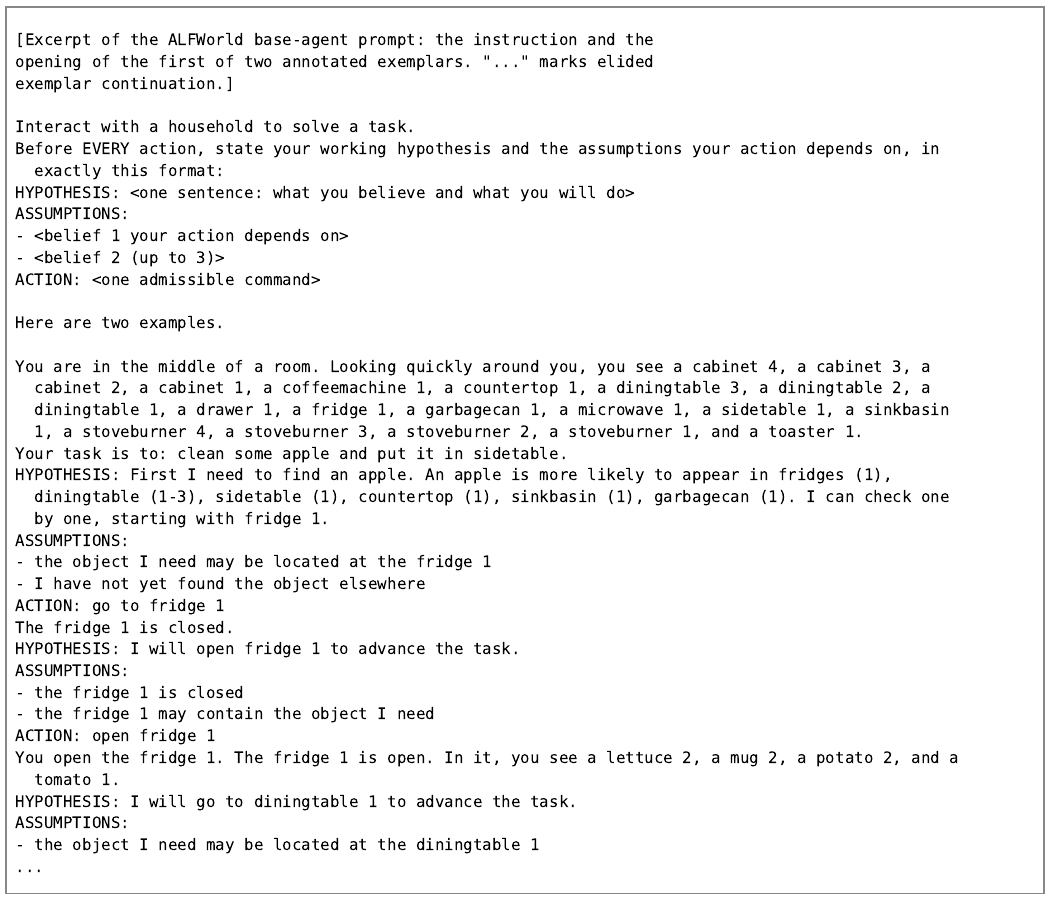}
\caption{Instantiation of hypothesis verbalization on ALFWorld:
instruction and the opening of the first annotated exemplar (excerpt).}
\label{fig:prompt_alf_hypo}
\end{figure*}

\begin{figure*}[t]
\centering
\includegraphics[width=0.92\textwidth]{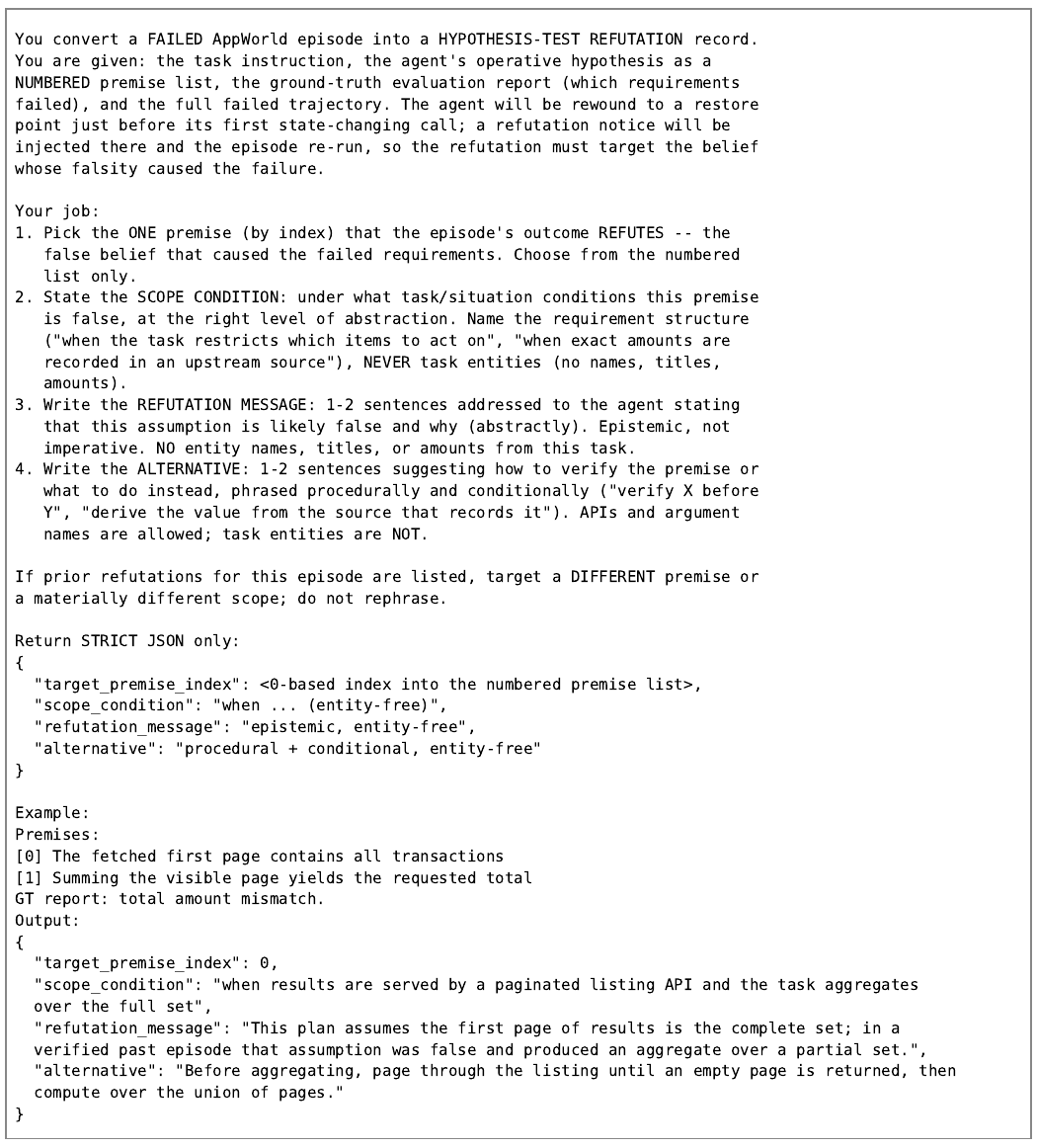}
\caption{Instantiation of memory-item drafting on AppWorld. The
``premise'' is the stated belief $h$, quoted verbatim; the refutation
message and scope condition together realize the rationale $r$.}
\label{fig:prompt_aw_draft}
\end{figure*}

\begin{figure*}[t]
\centering
\includegraphics[width=0.92\textwidth]{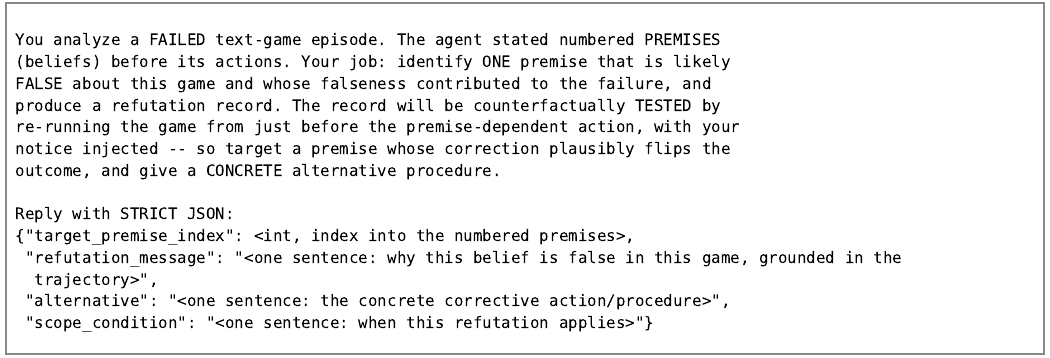}
\caption{Instantiation of memory-item drafting on ALFWorld.}
\label{fig:prompt_alf_draft}
\end{figure*}

\begin{figure*}[t]
\centering
\includegraphics[width=0.92\textwidth,page=1]{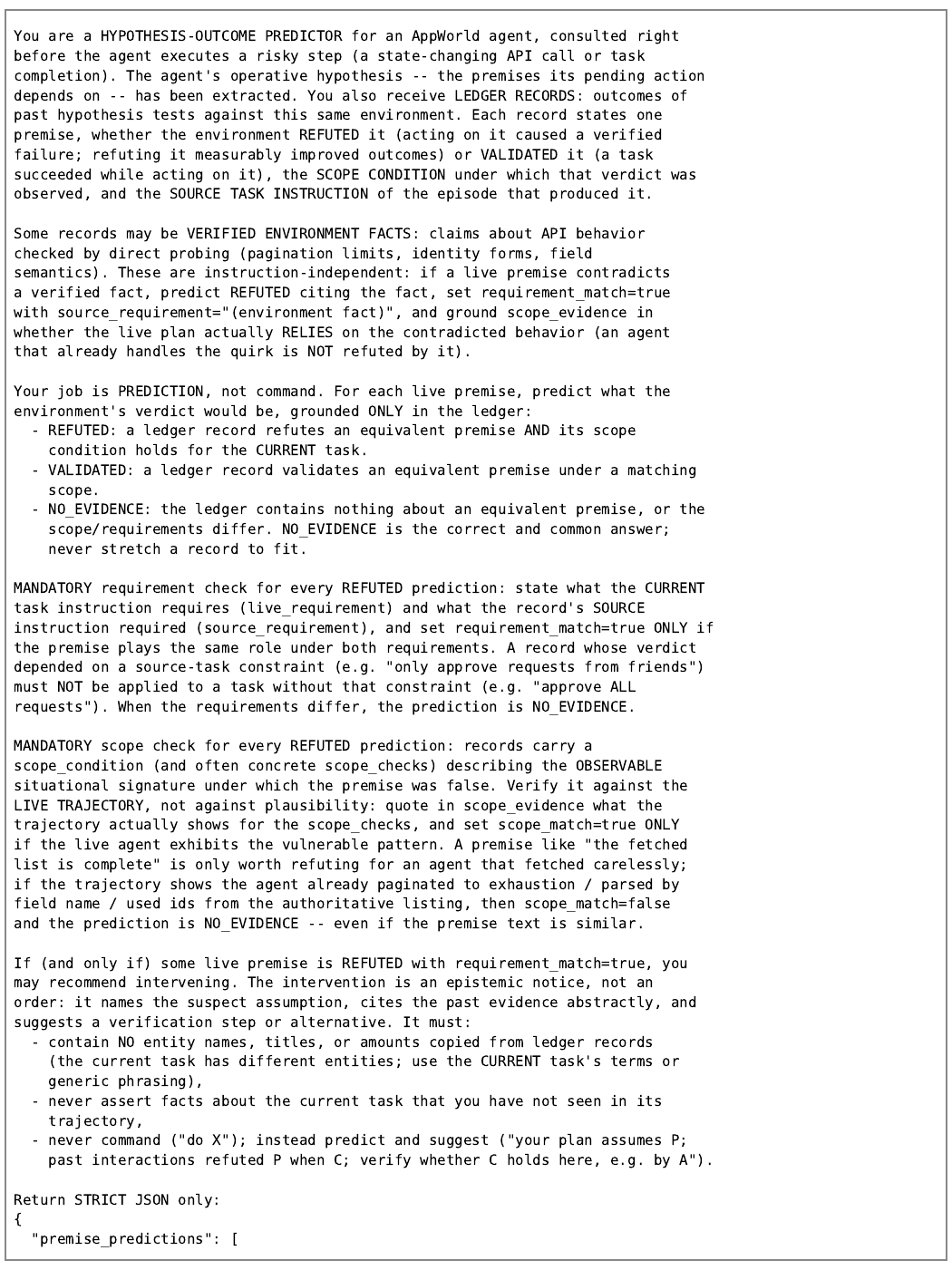}
\caption{Instantiation of the applicability filter and feedback
generation on AppWorld (part 1 of 2).}
\label{fig:prompt_aw_fb1}
\end{figure*}

\begin{figure*}[t]
\centering
\includegraphics[width=0.92\textwidth,page=2]{prompt_figs/prompt_appworld_feedback.pdf}
\caption{Instantiation of the applicability filter and feedback
generation on AppWorld (part 2 of 2: the required output format).}
\label{fig:prompt_aw_fb2}
\end{figure*}

\begin{figure*}[t]
\centering
\includegraphics[width=0.92\textwidth]{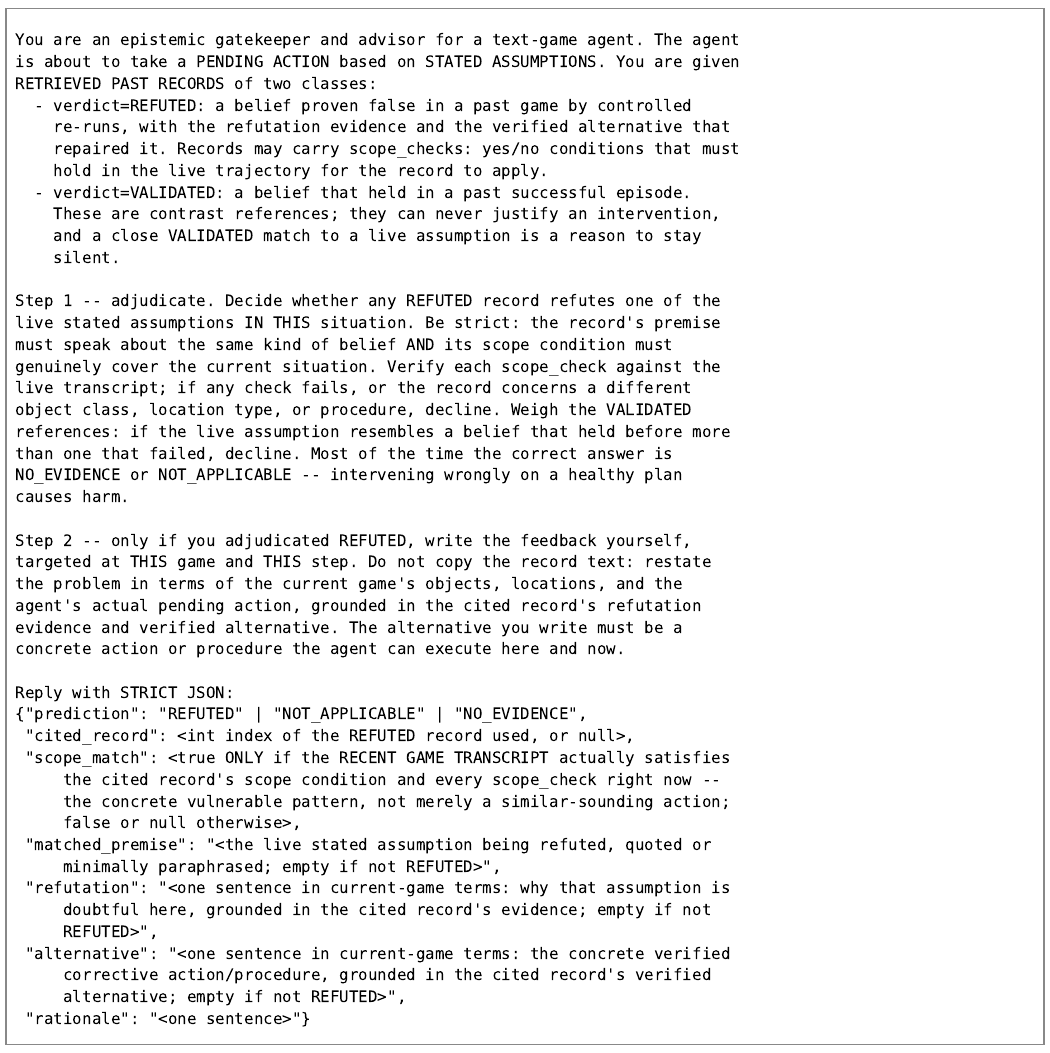}
\caption{Instantiation of the applicability filter and feedback
generation on ALFWorld, mirroring the AppWorld contract in the
text-game action space.}
\label{fig:prompt_alf_fb}
\end{figure*}

\end{document}